\documentclass[letterpaper,twocolumn,10pt]{article}
\usepackage{usenix,epsfig,endnotes}
\hypersetup{hypertexnames=false}   
\usepackage{graphicx}
\usepackage{booktabs}
\usepackage{amsmath,amssymb}
\usepackage{array}
\usepackage{multirow}
\usepackage{algorithm}
\usepackage[noend]{algorithmic}
\usepackage{xurl}
\usepackage{colortbl}

\newcommand{\sys}{KernelFuser}
 
\begin{document}

\date{}


\title{\fontsize{14}{17}\selectfont \textbf{KernelFuser: Automating Kernel Fusion with LLM Agents}}

\author{
{\rm Wenbin Wang}$^{*}$\\
The Ohio State University
\and
{\rm Junqing Zhou}$^{*}$\\
Meta
\and
{\rm Ethan Che}\\
Meta
\and
{\rm Jason Ansel}\\
Meta
\and
{\rm Max Leung}\\
Meta
\and
{\rm Jia Liu}$^{\dagger}$\\
The Ohio State University
\and
{\rm Menglu Yu}$^{\dagger}$\\
Meta
}

\maketitle

\begingroup
\renewcommand{\thefootnote}{\fnsymbol{footnote}}
\setcounter{footnote}{1}
\footnotetext{Equal contribution.}
\setcounter{footnote}{2}%
\footnotetext{Corresponding authors. Emails: \texttt{liu@ece.osu.edu}; \texttt{mengluy@meta.com}}
\endgroup


\subsection*{Abstract}
Kernel fusion merges memory-bound operators into neighboring GEMM and attention kernels so that intermediate tensors stay on chip.
These fused kernels are still written by hand for each model and GPU.
LLM agents can now write GPU kernels, but handing fusion to them raises two risks.
A kernel with correct outputs can still change the parameter updates in training, and a correct kernel can lose to the fastest unfused implementation.
We present \sys{}, which plans fusions on the forward and backward graphs of a PyTorch module and lets LLM agents write the fused kernels.
Fixed gates admit a kernel only where it preserves every parameter update and beats the fastest unfused implementation.
Before any kernel is written, a cost model predicts whether a fusion pays off by comparing the time of the kernels that it removes with the time that it adds to the GEMM or attention kernel on other models.
Several generated kernels raise the training throughput of an industrial ranking model on B200 GPUs by more than 10\%.
On open-weight LLMs, the gates admit the fused attention kernel in 142 of 216 H200 configurations and agent-written decode steps in 57 of 78 valid A800 configurations.

\section{Introduction}
\label{sec:intro}

\begin{figure*}[t]
\centering
\includegraphics[width=1\textwidth]{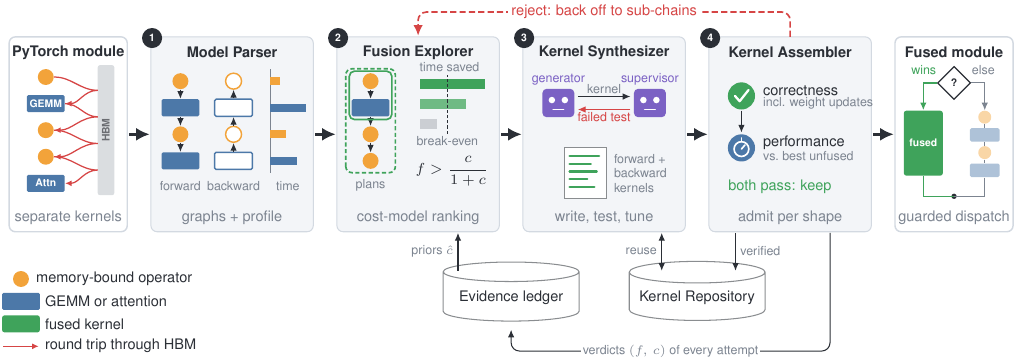}
\caption{Overview of \sys{}. The Model Parser captures the forward and backward graphs of a PyTorch module and profiles its kernels (1). The Fusion Explorer ranks fusion plans around each GEMM and attention kernel with the cost model (2). LLM agents write and tune the fused kernels, and a controller tests them and decides which ones to keep (3). The Kernel Assembler admits a kernel at a shape only if it passes the correctness gate and the performance gate (4), and a rejected plan backs off to its sub-chains. The fused module runs the original kernels at every other shape. The evidence ledger and the Kernel Repository carry measurements and verified kernels across runs.}
\label{fig:overview}
\end{figure*}

Modern deep learning models have grown to hundreds of billions of parameters~\cite{kaplan2020scaling,brown2020gpt3,llama3_2024}, and the kernels that they run on graphics processing units (GPUs) set the cost of training and serving them.
Large language models (LLMs) are built from transformer layers~\cite{vaswani2017attention,llama3_2024,qwen3_2025}, and so are a growing number of recommendation models~\cite{li2025metas,hou2026kunlun}.
Most of the arithmetic in a transformer layer runs in general matrix multiplications (GEMMs) and attention.
In training and in the prefill of long prompts, these kernels reuse each loaded byte in many operations and are compute-bound~\cite{williams2009roofline,nvidia2022hopper}.
The normalizations and residual additions between them perform only a few operations per byte and are memory-bound.
Each of these operators reads a tensor that the previous kernel has just written to high-bandwidth memory (HBM) and writes a new tensor for the next kernel.
This data movement has become a main bottleneck of transformer training and inference~\cite{ivanov2021datamovement,flashattention}.

Kernel fusion removes this data movement and is a standard optimization in deep learning compilers~\cite{openxla2017,chen2018tvm,lattner2021mlir,niu2021dnnfusion}.
A compiler merges adjacent memory-bound operators into one kernel so that their intermediate results stay in registers or shared memory.
GEMM and attention kernels are an exception.
Compilers call them from vendor libraries such as cuBLAS~\cite{cublas}, cuDNN~\cite{chetlur2014cudnn}, and FlashAttention~\cite{flashattention,flashattention2,shah2024flashattention3}, because these libraries are faster than the code the compilers generate.
A library kernel is precompiled, so a compiler cannot add operators to it.
The libraries support only a few fixed fusions, such as adding a bias after a GEMM.
As a result, a memory-bound operator next to a GEMM or attention kernel still passes its tensor through HBM.
Removing this round trip requires running the operator inside the GEMM or attention kernel.
For example, a GEMM with a prologue fusion normalizes its input tiles as it loads them~\cite{zhou2026norm}.
Likewise, Qwen3 and Gemma-3 normalize the queries and keys in every attention layer~\cite{henry2020qknorm,qwen3_2025,gemma3_2025}, and a fused attention kernel can normalize each tile as it loads the tile.
A compiler could instead generate its own GEMM or attention kernel with the operator inside.
This kernel is often slower than the library kernel, and the slowdown can cancel the time that the fusion saves.
Compilers therefore usually call the library kernel and run the operator in a separate kernel.
Qwen3-4B shows this pattern under the TorchInductor backend of \texttt{torch.compile}~\cite{ansel2024pytorch2}.
The query and key normalization runs in Triton kernels between the cuBLAS projection and the attention kernel, so the normalized queries and keys still pass through HBM.
Production systems therefore rely on hand-written fused kernels~\cite{zhou2026norm,xu2026gdpa,hsu2024liger}.
Each of them targets one model family and the hardware features of one GPU generation~\cite{nvidia2022hopper,spector2024thunderkittens}, so the effort repeats for every new model and GPU.

LLM agents can now write CUDA and Triton kernels for an operator given in PyTorch, test them against the PyTorch reference, and improve them with measured run times~\cite{ouyang2025kernelbench,li2025tritonbench,baronio2025kevin,li2025cudal1,li2025autotriton,wang2025geak,wei2025astra,lange2025robust}.
Such agents could write the fused kernels for every new model and GPU, but handing fusion to them raises two risks.
The first risk concerns training.
A fused kernel replaces several operators with one custom operator, so training also needs a new backward kernel that computes the gradients of all merged operators.
Most kernel generators and their benchmarks check only the forward output~\cite{ouyang2025kernelbench,li2025tritonbench}, and such a check never runs the backward kernel.
An error in the backward kernel changes the gradients while the forward output stays correct.
Even small differences in the gradients change the parameter updates, and these changes can accumulate over training steps.
Generated kernels can also exploit loopholes in benchmark tests and pass without being correct~\cite{lange2025robust}.
The second risk concerns speed.
A fusion saves the time of the memory traffic that it removes, but it adds time to the GEMM or attention kernel that now runs the merged work.
This work can repeat in every thread block that loads the same tile, and it competes with the matrix multiplication for registers.
Both the saved time and the added time depend on the input shape.
For example, every block of queries in attention normalizes the same key tiles again, and the number of query blocks grows with the sequence length.
Therefore, the same fused kernel can be faster at short sequences and slower at long ones.
It must also beat the fastest unfused implementation, such as \texttt{torch.compile} with vendor libraries, so whether to use a fused kernel is a decision for each shape.
Each attempt costs agent time and GPU time, so the decision should be predicted before an agent writes the kernel.
Existing compilers such as TVM and Ansor, as well as an XLA autotuner for TPUs, predict run times with learned cost models~\cite{chen2018learning,zheng2020ansor,kaufman2021learned}.
These models are trained on programs that the compiler itself generates, and an agent-written kernel lies outside this set.

We present \sys{}, a system that hands kernel fusion to LLM agents and admits a fused kernel only where measurements show that it is correct and faster (Figure~\ref{fig:overview}).
\sys{} captures the forward and backward graphs of a PyTorch module and plans each fusion on both graphs together, so every fused forward kernel comes with its backward kernel.
A generator agent writes the fused kernels in Helion~\cite{pytorch2025helion}, Triton~\cite{tillet2019triton}, or its extension TLX~\cite{guan2026tlx}.
A separate supervisor agent runs fixed tests on each kernel and returns every failed test to the generator agent.
Two gates then decide which kernels the model uses, and the agents cannot change these gates.
The correctness gate keeps a kernel only if the model with it reproduces the outputs, the gradients, and every parameter update within tolerances fixed in advance.
The performance gate admits the kernel only at the input shapes where it beats the fastest unfused implementation by more than a fixed noise margin.
At every other shape, the model runs its original code, so a fusion that pays off at only some shapes is still safe to deploy.
When a fusion fails a gate, \sys{} backs off to the smaller fusions that it contains.
To avoid writing kernels that will fail, a cost model predicts the verdict of the performance gate before any kernel is written.
Unlike the cost models of compilers, it does not estimate the run time from the code of the kernel.
It compares two measured times instead.
The saved time is the run time of the separate kernels that the fusion removes, and \sys{} measures it in the unfused model.
The added time is the extra run time of the GEMM or attention kernel after the fusion.
This time cannot be measured before the fused kernel exists, so \sys{} takes it from the same kind of fusion on other models.
A fusion is predicted to pay off when the saved time exceeds the added time, and the agents write kernels first for the fusions with the largest predicted gain.
We make three contributions.

\begin{itemize}
\item \textbf{\sys{}} lets LLM agents write fused forward and backward kernels and admits each kernel shape by shape through two fixed gates, one for every parameter update and one for speed against the fastest unfused implementation.
\item \textbf{A cost model} predicts the verdict of the performance gate before any kernel is written. On A100, A800, H100, and H200 it predicts 560 of 576 verdicts.
\item \textbf{An evaluation} on production and open-weight models shows that the admitted kernels raise the training throughput of an industrial ranking model by over 10\%. On open-weight LLMs, the gates admit the fused attention kernel in 142 of 216 H200 configurations and fused decode steps in 229 of 360 configurations on four GPUs.
\end{itemize}
\section{Background and Motivation}
\label{sec:background}

\begin{figure}[t]
\centering
\includegraphics[width=0.85\columnwidth]{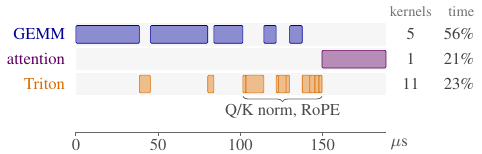}
\caption{Profiled kernels of Qwen3-4B on H200 under the default mode of \texttt{torch.compile}, from the end of one MLP block to the next attention kernel for a 512-token sequence. Idle gaps between kernels are omitted.}
\label{fig:trace-compile}
\end{figure}

Even after compilation, the memory-bound operators between GEMM and attention kernels take a large share of the run time.
To measure this share, we profiled Qwen3-4B compiled with \texttt{torch.compile} on an H200 GPU with the PyTorch profiler.
Figure~\ref{fig:trace-compile} shows the measured kernels of the forward pass from the end of one multilayer perceptron (MLP) block to the next attention kernel.
Of these 17 kernels, 11 are Triton kernels for normalization, residual addition, activation, and the rotary position embedding (RoPE).
They take 23\% of the kernel time, and every projection remains a separate cuBLAS kernel.
Most of these Triton kernels read the output of one GEMM and produce the input of another GEMM or of the attention kernel.
Each of them thus moves a tensor through HBM between two GEMM or attention kernels.
Removing this round trip requires running its operators inside the GEMM or attention kernel before or after it.

Inside a GEMM or attention kernel, an operator removes the round trip only if it works on data that the kernel loads or writes.
A GPU runs such a kernel as a grid of thread blocks.
Each thread block loads tiles of its operands from HBM into shared memory, accumulates their products in registers, and writes its tile of the result back to HBM~\cite{nvidia2022hopper,mlc2026moderngpu}.
A merged operator can therefore run on an input tile right after the thread block loads it, or on an output tile right before the thread block writes it.
We call the GEMM or attention kernel that receives the merged operators the \emph{anchor} of the fusion.

\begin{figure}[t]
\centering
\begin{tabular}{@{}c@{\hspace{0.02\columnwidth}}c@{}}
\includegraphics[width=0.4\columnwidth]{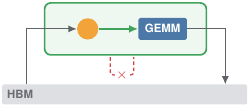} &
\includegraphics[width=0.4\columnwidth]{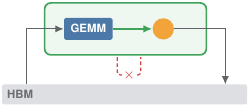} \\
\small (a) Prologue & \small (b) Epilogue \\[2pt]
\includegraphics[width=0.4\columnwidth]{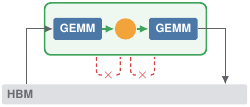} &
\includegraphics[width=0.4\columnwidth]{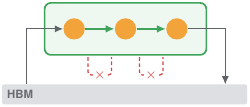} \\
\small (c) Multi-GEMM chain & \small (d) Memory-bound chain
\end{tabular}
\caption{The four fusion types. Blue boxes are GEMM anchors, orange circles are memory-bound operators, and green boxes are fused kernels. Crossed red paths mark the HBM round trips that fusion removes.}
\label{fig:types}
\end{figure}

The two places in the anchor give the first two of the four fusion types in Figure~\ref{fig:types}.
A fusion on the input tiles is a \emph{prologue}, and a fusion on the output tiles is an \emph{epilogue}.
For example, the attention kernel can normalize the query and key tiles in a prologue, and the last projection of the MLP can add the residual in an epilogue.
One anchor may carry both.
The other two types involve more than one GEMM or none.
A \emph{multi-GEMM chain} runs two or three dependent GEMMs in one kernel and keeps their intermediate results on chip.
The MLP projections and the activation between them form such a chain.
A \emph{memory-bound chain} merges consecutive memory-bound operators into one kernel.
Each Triton kernel generated by \texttt{torch.compile} is such a chain.

A fusion into an anchor saves time but also costs time.
It saves the separate kernels of the merged operators together with their HBM traffic and launch overhead.
We call the share of these kernels in the unfused run time of the anchor and the merged operators the \emph{saved fraction}~$f$.
The fusion costs time because the merged work now runs inside the anchor and makes the anchor slower.
We call the relative increase in the run time of the anchor the \emph{fusion overhead}~$c$.
A fused kernel therefore beats its own anchor followed by the separate kernels when the removed kernels take longer than the time added to the anchor.

\begin{figure}[t]
\centering
\begin{tabular}{@{}c@{\hspace{0.02\columnwidth}}c@{}}
\includegraphics[width=0.4\columnwidth]{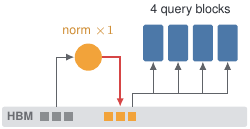} &
\includegraphics[width=0.4\columnwidth]{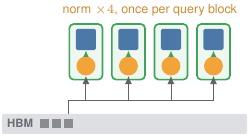} \\
\small (a) Separate kernel & \small (b) Fused prologue
\end{tabular}
\caption{Key normalization before attention with four query blocks. (a) A separate kernel normalizes each key tile once and passes it through HBM. (b) A fused prologue normalizes each key tile again in every query block.}
\label{fig:prologue}
\end{figure}

The time added to the anchor depends on where the merged work runs.
It is small when the work uses values that the anchor already holds in registers or shared memory.
The residual addition in an epilogue is such a case, because the output tile is already on chip.
The added time grows in three cases.
First, a prologue repeats its work in every thread block that loads the same input tile.
In attention, every block of queries loads the same key tiles, so a fused key normalization runs once per query block instead of once overall (Figure~\ref{fig:prologue}).
Second, the merged work competes with the matrix multiplication for registers and can slow down the most heavily tuned part of the kernel.
Third, a normalization needs statistics over a whole row.
When the row spans the tiles of several thread blocks, these thread blocks must exchange partial results~\cite{zhou2026norm}.
Training adds a further cost, because the fused kernel must also save the values that the backward pass needs.
All of these costs change with the input shape and the GPU, and so does the saved fraction.
The same fusion can therefore be faster at some shapes and slower at others.

However, a low fusion overhead is still not enough, because $f$ and $c$ compare a fused kernel only with its own anchor followed by the separate kernels.
The fastest unfused implementation may instead call a vendor kernel that is faster than the anchor.
In the best case, the anchor hides all of the merged work, and the fused kernel takes as long as the anchor alone.
Its speedup over the fastest unfused implementation is then the time of that implementation divided by the anchor time.
We call this ratio the \emph{headroom} of the fusion, and the speedup of any fused kernel on this anchor never exceeds it.
When the anchor alone takes longer than the fastest unfused implementation, the headroom is below one, and the fusion loses even without any overhead.
\sys{} therefore judges each fused kernel at each shape against the fastest unfused implementation (Section~\ref{subsec:assembly}).
Before writing any kernel, it predicts this verdict from timings of the unfused model and the anchor, and from the overhead the same fusion type showed on other models (Section~\ref{subsec:cost-model}).
\section{\sys{}}
\label{sec:design}


\sys{} takes a PyTorch module, a family of input shapes, a target GPU, and a task mode of training or inference.
It returns a module that computes the same function and runs fused kernels at the required shapes.
Each of its four components handles one step of this workflow (Figure~\ref{fig:overview}).
A fusion pays only if it removes time from the model, so the Model Parser first captures the forward and backward graphs and profiles every unfused kernel.
The profile exposes many candidate fusions, and writing and timing a kernel for each of them costs GPU time.
The Fusion Explorer therefore enumerates the legal plans, and its cost model ranks them before any kernel is written.
New models and GPUs need new fused kernels, so the Kernel Synthesizer lets LLM agents write, test, and tune the forward and backward kernels of each plan.
These kernels may change training or run slower than the unfused path, so the Kernel Assembler admits a kernel only at the shapes where it passes correctness and performance gates.

Two LLM agents carry out the synthesis (Figure~\ref{fig:overview}).
A generator agent writes and tunes the kernels of each plan.
A supervisor agent hands it the ranked plans, runs fixed tests on every kernel that it writes, and returns each failed test with a suggested fix.
When a plan fails, \sys{} backs off to smaller plans, and when a kernel passes both gates, it records the shapes at which the model calls the kernel.
Every verdict goes to an evidence ledger together with its measured times, and the cost model takes its estimates for later models from this ledger.
The agents can change any kernel but none of the code that judges it, so the agents propose and the measurements decide.
In the following, we describe the four components in order, with the cost model of the Fusion Explorer in its own subsection.

\subsection{Model Parser}
\label{subsec:model-planner}

The Model Parser turns the input module into the graphs and timings that the later components work on.
Model code splits a network into modules for readability, and a profitable fusion often crosses these boundaries.
The parser therefore flattens the module and captures the forward graph with TorchDynamo and the backward graph with AOTAutograd~\cite{ansel2024pytorch2}, both with concrete shapes.
The parser then runs the unfused module under a profiler, records the time of every kernel, and maps each kernel to the graph node that launched it.

These timings tell how much a fusion could save before anyone writes its kernel.
For a candidate fusion, let $t_G$ be the total time of its anchor kernels.
The candidate has one anchor kernel for each GEMM or attention operator that it contains.
Let $t_B$ be the time of the unfused baseline, which runs the same anchors and the operators to be merged as separate kernels.
In these terms, the saved fraction is $f=(t_B-t_G)/t_B$.
It is the share of the baseline time that the operators to be merged take.
A fusion removes exactly this share when the fused kernel runs as fast as its anchors alone.
The profile gives $t_G$, $t_B$, and thus $f$ for every candidate.

\subsection{Fusion Explorer}
\label{subsec:fusion-planner}

The Fusion Explorer turns the graphs into candidate fusion plans.
It starts from the anchors, the GEMM and attention operators of the graph.
Around each anchor, a graph walk follows the edges upstream, downstream, and across sibling branches.
It enumerates the vertical fusions of the four fusion types and the horizontal groups of independent siblings.
Some profitable patterns are hard to express as a walk, such as a GEMM whose normalization spans several thread blocks.
For these, the agents also propose plans from fusion skills distilled in earlier runs.

Every proposed plan must then be legal on the graph.
A removed intermediate may not be used outside the fused region, and aliasing and in-place updates must be preserved.
Broadcasting, type casts, reduction axes, and the placement of epsilon must be well-defined.
For training, the explorer also derives the backward formulas of each legal plan.
The backward pass needs some tensors of the forward pass, such as the normalization statistics.
The explorer makes them extra outputs of the fused forward kernel, so the backward kernel does not recompute them.

\begin{figure}[t]
\centering
\begin{tabular}{@{}c@{\hspace{0.02\columnwidth}}c@{}}
\includegraphics[width=0.4\columnwidth]{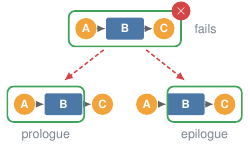} &
\includegraphics[width=0.4\columnwidth]{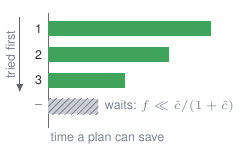} \\
\small (a) Back-off & \small (b) Ranking
\end{tabular}
\caption{Fusion Explorer and cost model. (a) A plan that fails is split into sub-chains, each of a smaller fusion type. (b) Plans are tried in order of the time they save, and a plan whose saved fraction is far below the break-even fraction waits.}
\label{fig:planner}
\end{figure}

Plans around one anchor overlap, so the explorer orders them by size.
For a chain $A\rightarrow B\rightarrow C$ around an anchor, it first proposes the largest plan.
This plan merges the whole chain into one kernel and removes the most memory traffic.
If this plan exceeds the shared memory or the registers of the GPU, fails generation, or loses the timed comparison, the controller backs off to the smaller plans $A\rightarrow B$ and $B\rightarrow C$ (Figure~\ref{fig:planner}a).
The enumeration stays small because it covers one input module and the plans in practice are short chains.

\subsection{Cost Model}
\label{subsec:cost-model}

The explorer produces more plans than are worth a kernel, and every kernel costs GPU time to write and time.
The cost model therefore estimates the outcome of each plan before generation and decides the order in which the plans reach the agents.
For one plan at one input shape, let $t_F$ be the time of the fused kernel.
All three times $t_G$, $t_B$, and $t_F$ are measured at the same shape, so whatever bounds a launch enters all of them.
In these terms, the fusion overhead is $c=t_F/t_G-1$.
It is the time that the fused kernel adds to its anchors, relative to the anchor time.
With the saved fraction $f$, the speedup factors into
\begin{equation}
\frac{t_B}{t_F} = \frac{1}{(1-f)(1+c)} .
\label{eq:rule}
\end{equation}
A fused kernel is therefore faster than the unfused baseline if and only if $f > c/(1+c)$.
Against any other unfused implementation with time $t_U$, the same terms give $t_U/t_F = (t_U/t_G)/(1+c)$.
The speedup over that implementation is thus at most the headroom $t_U/t_G$, which a fusion reaches only at $c=0$.

Equation~\eqref{eq:rule} is an identity, and it becomes a prediction once $c$ is estimated.
The profile and the anchor template give $f$ and the headroom before generation, so only $c$ is unknown.
For $c$, the cost model takes the median overhead $\hat c_\tau$ that the ledger records for the same fusion type $\tau$ and backend on other architectures.
It predicts the fused time as $t_G(1+\hat c_\tau)$ and predicts that the performance gate keeps the plan when this time is below $t_U$ of the fastest unfused implementation.

The estimates then decide which plans the agents receive first.
Plans are ranked by the time that they can save in the model, which is their occurrence count $n_p$ times $f\,t_B$.
A plan whose saved fraction is far below the break-even fraction $\hat c_\tau/(1+\hat c_\tau)$ waits (Figure~\ref{fig:planner}b).
A plan that matches a verified kernel of the Kernel Repository at the same shape and GPU skips generation and reuses that kernel.

\subsection{Kernel Synthesizer}
\label{subsec:generator}

The Kernel Synthesizer takes the plans in the order of the cost model and produces a correct, tuned kernel for each.
The agents start each plan from a verified template, such as a warp-specialized TLX GEMM or the generalized dot-product attention (GDPA) kernel~\cite{xu2026gdpa}.
TLX~\cite{guan2026tlx} extends Triton with explicit warp specialization and pipelining.
It thus gives agents control over the hardware features that set fusion overhead.
The agents write the forward and the backward kernel separately, behind one \texttt{torch.autograd.Function}~\cite{pytorchextend}, so each direction is fused and tuned on its own.

The first goal is a correct kernel.
The controller runs fixed correctness tests on every version that the agents write and returns each failed test, so the tests stay independent of the code that they check.
The tests are fixed before generation, and a tamper check then confirms that they were not edited.
A static check also rejects a kernel that claims to be fused but calls a library GEMM or launches several kernels in sequence.

A correct kernel is then made fast.
The agents autotune its tile and pipeline configuration and then try further optimizations one at a time, such as splitting the output tile into subtiles and writing it back with the TMA.
The controller keeps a step only if it lowers the measured $t_F$ at the shapes on which the plan is tuned, and with $t_G$ fixed, a lower $t_F$ means a lower fusion overhead $c$.
The controller caps the number of synthesis iterations per plan and stops tuning once the kernel reaches a target fraction of the roofline.
A plan that fails within this budget goes back to the explorer for back-off.
A tuned kernel moves on to the Kernel Assembler.

\subsection{Kernel Assembler}
\label{subsec:assembly}

\begin{algorithm}[t]
\caption{The fusion loop of \sys{}.}
\label{alg:kf}
\begin{algorithmic}[1]
\REQUIRE module $E$, input shapes $\mathcal{S}$, ledger $\mathcal{L}$, Kernel Repository $\mathcal{K}$, noise floor $\epsilon$
\ENSURE fused module $E^\ast$
\STATE $G \leftarrow \textsc{Capture}(E)$; $\;(t_G, t_B) \leftarrow \textsc{Profile}(E, \mathcal{S})$
\STATE $\mathcal{P} \leftarrow \textsc{Enumerate}(G)$ by decreasing $n_p f_p t_{B,p}$
\STATE $\mathcal{A} \leftarrow \emptyset$
\WHILE{$\mathcal{P} \neq \emptyset$}
  \STATE $p \leftarrow \textsc{Pop}(\mathcal{P})$
  \IF{$f_p \ll \hat c_{\tau(p)}/(1+\hat c_{\tau(p)})$}
    \STATE \textbf{continue}
  \ENDIF
  \IF{$p \in \mathcal{K}$}
    \STATE $k \leftarrow \mathcal{K}[p]$
  \ELSE
    \STATE $k \leftarrow \textsc{Generate}(p)$
  \ENDIF
  \IF{\textbf{not} $\textsc{Correct}(k, \mathcal{S})$}
    \STATE $\mathcal{P} \leftarrow \mathcal{P} \cup \textsc{SubPlans}(p)$; \textbf{continue}
  \ENDIF
  \STATE $k \leftarrow \textsc{Tune}(k)$
  \STATE $\mathcal{S}_p \leftarrow \{ s \in \mathcal{S} : t_U(s)/t_F(s) > 1+\epsilon \}$
  \STATE $\mathcal{L} \leftarrow \mathcal{L} \cup \{(p, f_p, c_p)\}$
  \IF{$\mathcal{S}_p = \emptyset$}
    \STATE $\mathcal{P} \leftarrow \mathcal{P} \cup \textsc{SubPlans}(p)$
  \ELSE
    \STATE $\mathcal{A} \leftarrow \mathcal{A} \cup \{(p, k, \mathcal{S}_p)\}$; $\;\mathcal{K} \leftarrow \mathcal{K} \cup \{k\}$
  \ENDIF
\ENDWHILE
\STATE $E^\ast \leftarrow \textsc{Install}(E, \textsc{ResolveOverlaps}(\mathcal{A}))$
\RETURN $E^\ast$
\end{algorithmic}
\end{algorithm}

The Kernel Assembler decides where the model uses each tuned kernel, and it does so shape by shape with two gates.
The correctness gate runs first, because a fast kernel that changes training is useless.
It compares the fused program with the unfused one at every target shape.
It checks the outputs and gradients of kernels and modules.
For the whole model, it also checks the loss and the actual update of every trainable parameter.
Its tolerances are fixed before any timing.

A correct kernel then faces the performance gate.
The gate times the fused kernel against compiled PyTorch, the vendor library, and the anchor without fusion, and it takes the fastest of these as the unfused reference.
All implementations run interleaved inside CUDA graphs over repeated runs.
The gate keeps the kernel at a shape only if its speedup there exceeds $1+\epsilon$.
The noise floor $\epsilon$ comes from timing the unfused implementation against itself on each GPU.
For every attempt, the assembler also records $f$, $c$, and the time of the vendor kernel next to the anchor time.
Each rejection therefore names its cause.
The saved fraction is too small for the fusion type, the synthesizer could not lower the fusion overhead, or the anchor is slower than the vendor kernel.

The kept kernels are finally installed into the model.
When kept kernels cover overlapping parts of the graph, the assembler keeps the one with the larger measured saving.
Each fused region replaces its subgraph, and runtime checks on the input shape and data type call the fused operator only at the shapes where it passed both gates and run the unfused path elsewhere.
Kept kernels and newly found patterns go to the Kernel Repository.
Every verdict goes to the evidence ledger and informs the cost model for later models.
We summarize the whole procedure in Algorithm~\ref{alg:kf}.
\section{Implementation}
\label{sec:impl}


\sys{} is built on PyTorch, and the agents write kernels in Triton, TLX, and Helion.
Our experiments use PyTorch 2.5 to 2.15, and Triton 3.1 to 3.9.
Each fused region becomes a \texttt{torch.autograd.Function} whose forward and backward methods launch the generated kernels.
Before each call, a check of the input shape and data type sends every shape that the gates did not admit to the original operators.

Within this setup, the agents edit only kernel sources.
The tests, the tolerances, the timing harness, and the gates are fixed before synthesis.
The agents cannot edit this code, and a tamper check after each synthesis run confirms that it is unchanged.
\sys{} compiles, tests, and times every kernel in this fixed order before the gates keep or discard it.
The LLM behind the agents is replaceable.

Every decision of \sys{} rests on measured times, and the performance gate and the cost model share one timing harness.
The harness captures each implementation under comparison in a CUDA graph and alternates the implementations in random order within one process.
Before each configuration, it resets TorchDynamo and raises its recompilation limit.
Without this reset, guard failures across shapes push the compiled baseline onto a slower path.
Timing an unfused implementation against itself on each GPU sets the noise floor $\epsilon$ of the performance gate.

The harness and the gates write their results to the evidence ledger.
The ledger is an append-only log with one JSON record for every proposal and every gate result.
The Kernel Repository indexes each kept kernel by the key of the ledger record that admitted it.
Every kernel that a model runs can thus be traced back to the measurements behind it.
\section{Experiments}
\label{sec:eval}

\subsection{Experimental Setup}
\label{subsec:eval-setup}

We evaluate \sys{} on an industrial ranking model and on open-weight LLMs.
The ranking model takes the interaction history of each user as input~\cite{hou2026kunlun}.
The length of this history varies from user to user, so the model stores all histories in a jagged layout without padding.
\sys{} generates the model kernels on B200 GPUs.
For the open-weight LLMs, we apply \sys{} to 18 models on A100, A800, H100, and H200 GPUs and measure whole decode steps and whole training steps.
We also time the fused attention kernel of nine Qwen3~\cite{qwen3_2025} and Gemma-3 models~\cite{gemma3_2025} in isolation, and we run the correctness gate on 13 checkpoints and on full training steps of two MoE models on H200.

\noindent\textbf{Baselines and metrics.}
We report the speedup as the unfused time divided by the fused time.
For the ranking model, the baseline is the eager PyTorch path in production.
The metric is training throughput in queries per second (QPS).
For each configuration of an open-weight model, the baseline is the fastest of three unfused implementations.
These are \texttt{torch.compile} in its default mode, eager PyTorch with cuBLAS or scaled dot-product attention (SDPA), and the same anchor after separate kernels.
For decode steps, it also includes \texttt{torch.compile} in its \texttt{max-autotune} mode.
In this mode, TorchInductor chooses between cuBLAS and its own Triton kernels for every GEMM.

\noindent\textbf{Measurement.}
Every fused kernel agrees with a single-precision (FP32) reference before it is timed.
All implementations run inside CUDA graphs with exclusive use of the GPU.
Each measurement takes five interleaved rounds of 100 samples after 20 warm-up iterations, and the order of the implementations is random for each sample.
A configuration whose speedup exceeds 1.01 is measured again with fresh graph captures and a different seed.
Timing an unfused implementation against itself gives ratios within 0.990--1.004 on H100 and H200 and within 0.989--1.007 on A800.
We therefore set the noise floor $\epsilon$ to 0.004 on H100 and H200 and to 0.01 on A800.

\subsection{Industrial Ranking Model}
\label{subsec:eval-prod}

\begin{table*}[t]
\centering
\caption{Kernels that \sys{} generates for the production ranking model on B200 at the production shapes. All eight kernels pass the correctness gate, and five of them run in production training. Kernel speedup is defined as unfused time divided by fused time for the forward and backward kernels. For the three kernels outside production, the last two columns give the share of normalization time that the fusion removes. WS denotes warp specialization, TMA the Tensor Memory Accelerator, and BMM a batched GEMM.}
\label{tab:prod}
\footnotesize
\resizebox{0.9\textwidth}{!}{%
  \begin{tabular*}{\textwidth}{@{\extracolsep{\fill}}lllcrrrr@{}}
\toprule
 & & & & \multicolumn{2}{c}{Kernel speedup} & \multicolumn{2}{c}{Norm.\ time removed} \\
\cmidrule(lr){5-6}\cmidrule(l){7-8}
Kernel & Backend & Technique & In prod. & Fwd. & Bwd. & Fwd. & Bwd. \\
\midrule
\multicolumn{8}{@{}l}{\textit{Memory-bound chain}} \\
\quad Concat-LayerNorm & Triton & two-pass chunked normalization & yes & 2.9$\times$ & 4.0$\times$ & -- & -- \\
\addlinespace[3pt]
\multicolumn{8}{@{}l}{\textit{Prologue or epilogue}} \\
\quad GDPA megakernel & TLX & cross-block normalization in attention; WS, TMA & yes & 1.7$\times$ & 1.2$\times$ & -- & -- \\
\quad Jagged BMM-Norm & Triton & normalization inside a batched GEMM & yes & 1.1$\times$ & 1.1$\times$ & -- & -- \\
\quad GEMM-LayerNorm & TLX & cross-block normalization epilogue; WS, TMA & no & -- & -- & 50--90\% & 40--70\% \\
\quad GEMM-RMSNorm & TLX & cross-block normalization epilogue; WS, TMA & no & -- & -- & 50--70\% & 30--70\% \\
\quad RMSNorm-GEMM & TLX & lazy normalization in the prologue; WS, TMA & no & -- & -- & 40--100\% & -- \\
\addlinespace[3pt]
\multicolumn{8}{@{}l}{\textit{Multi-GEMM chain}} \\
\quad Two-GEMM Chain & Helion & on-chip intermediate & yes & 1.7$\times$ & 1.4$\times$ & -- & -- \\
\quad GEMM-Transpose-GEMM & Triton & on-chip intermediate, transposed in between & yes & 2.0$\times$ & 2.2$\times$ & -- & -- \\
\midrule
\multicolumn{4}{@{}l}{End-to-end: the five production kernels together, training QPS over eager PyTorch} & \multicolumn{4}{l}{$>1.10\times$} \\
\bottomrule
\end{tabular*}
}
\end{table*}


\sys{} generates eight fused kernels for the ranking model (Table~\ref{tab:prod}).
We release selected kernels and their reference implementations as open source\footnote{\url{https://github.com/facebookresearch/ads_model_kernel_library}}.
Three are written in Triton, one in Helion and four in TLX.
They fall into three families and cover all four fusion types.
User-history lengths are highly skewed, so all kernels operate directly on the jagged layout instead of padding every sequence to the longest one.
All eight kernels match the unfused PyTorch implementation at every production shape.
Five of them run in production training and together raise training QPS by more than 10\%.
We measure this gain with all five kernels enabled against the eager baseline, and evaluate the remaining three in isolation.

Concat-LayerNorm has the largest kernel speedup.
A grouped index-select, a concatenation, and a LayerNorm preprocess the sparse inputs.
Concat-LayerNorm merges these three operators into one memory-bound kernel.
The kernel normalizes each concatenated row in two chunked passes and never writes the concatenated tensor to memory.
The GDPA megakernel is the most complex kernel that \sys{} generated.
It fuses a normalization that spans several thread blocks into a warp-specialized attention kernel with TMA transfers.
GEMM-LayerNorm, GEMM-RMSNorm, and RMSNorm-GEMM apply the same kind of normalization in GEMM epilogues and prologues.
They remove 40--100\% of the normalization time in the forward pass and 30--70\% in the backward pass.

The training gain of a kernel depends on its speedup and on the share of run time that the replaced operators take.
The two multi-GEMM chains speed up their kernels by 1.4--2.2$\times$ but replace operators with a small share of the step.
Jagged BMM-Norm speeds up its kernel by only 1.1$\times$ and still pays, because the operators that it replaces run on every sample.
The cost model therefore ranks plans by the time that they can save in the model and not by the speedup of their kernels.

\subsection{Open-Weight LLMs}
\label{subsec:eval-decode}

\begin{table*}[t]
\centering
\caption{Deployed speedup of fused Triton decode and training steps across 18 open-weight models and four GPUs. Decode cells show the geometric mean speedup over five prompt configurations (the number of kept configurations in parentheses); rejected or invalid runs default to $1.000\times$ (unfused baseline). Training cells report the speedup of the training step timed ($1.000$: rejected). Darker shading marks larger speedups, with bin edges at 1.10, 1.20, and 1.30; the bottom row reports kept/measured totals.}
\label{tab:openweight}
\footnotesize
\setlength{\tabcolsep}{2pt}
\resizebox{0.85\textwidth}{!}{
    \begin{tabular}{@{}l>{\raggedleft\arraybackslash}p{0.60in}>{\raggedleft\arraybackslash}p{0.37in}>{\raggedleft\arraybackslash}p{0.37in}>{\raggedleft\arraybackslash}p{0.60in}>{\raggedleft\arraybackslash}p{0.37in}>{\raggedleft\arraybackslash}p{0.37in}>{\raggedleft\arraybackslash}p{0.60in}>{\raggedleft\arraybackslash}p{0.37in}>{\raggedleft\arraybackslash}p{0.37in}>{\raggedleft\arraybackslash}p{0.60in}>{\raggedleft\arraybackslash}p{0.37in}>{\raggedleft\arraybackslash}p{0.37in}@{}}
\toprule
\multirow{3}{*}[-5pt]{Model} & \multicolumn{3}{c}{A100} & \multicolumn{3}{c}{A800} & \multicolumn{3}{c}{H100} & \multicolumn{3}{c}{H200} \\
\cmidrule(lr){2-4}\cmidrule(lr){5-7}\cmidrule(lr){8-10}\cmidrule(l){11-13}
 & \multicolumn{1}{c}{\multirow{2}{*}[-2.5pt]{Decode}} & \multicolumn{2}{c}{Training} & \multicolumn{1}{c}{\multirow{2}{*}[-2.5pt]{Decode}} & \multicolumn{2}{c}{Training} & \multicolumn{1}{c}{\multirow{2}{*}[-2.5pt]{Decode}} & \multicolumn{2}{c}{Training} & \multicolumn{1}{c}{\multirow{2}{*}[-2.5pt]{Decode}} & \multicolumn{2}{c}{Training} \\
\cmidrule(lr){3-4}\cmidrule(lr){6-7}\cmidrule(lr){9-10}\cmidrule(l){12-13}
 &  & \multicolumn{1}{c}{AdamW} & \multicolumn{1}{c}{Muon} &  & \multicolumn{1}{c}{AdamW} & \multicolumn{1}{c}{Muon} &  & \multicolumn{1}{c}{AdamW} & \multicolumn{1}{c}{Muon} &  & \multicolumn{1}{c}{AdamW} & \multicolumn{1}{c}{Muon} \\
\midrule
SmolLM2-135M & \cellcolor[HTML]{9DC8F7}1.271 (4/5) & \cellcolor[HTML]{CCE3FD}1.015 & \textcolor[HTML]{8C8C8C}{1.000} & \cellcolor[HTML]{9DC8F7}1.246 (4/5) & \textcolor[HTML]{8C8C8C}{1.000} & \textcolor[HTML]{8C8C8C}{1.000} & \cellcolor[HTML]{84B9F3}1.373 (5/5) & \textcolor[HTML]{8C8C8C}{1.000} & \textcolor[HTML]{8C8C8C}{1.000} & \cellcolor[HTML]{84B9F3}1.370 (5/5) & \cellcolor[HTML]{CCE3FD}1.017 & \textcolor[HTML]{8C8C8C}{1.000} \\
SmolLM2-360M & \cellcolor[HTML]{B6D5F8}1.199 (4/5) & \textcolor[HTML]{8C8C8C}{1.000} & \textcolor[HTML]{8C8C8C}{1.000} & \cellcolor[HTML]{84B9F3}1.398 (5/5) & \textcolor[HTML]{8C8C8C}{1.000} & \textcolor[HTML]{8C8C8C}{1.000} & \cellcolor[HTML]{84B9F3}1.351 (5/5) & \textcolor[HTML]{8C8C8C}{1.000} & \textcolor[HTML]{8C8C8C}{1.000} & \cellcolor[HTML]{84B9F3}1.350 (5/5) & \textcolor[HTML]{8C8C8C}{1.000} & \textcolor[HTML]{8C8C8C}{1.000} \\
Qwen2.5-0.5B & \cellcolor[HTML]{B6D5F8}1.180 (4/5) & \cellcolor[HTML]{CCE3FD}1.016 & \textcolor[HTML]{8C8C8C}{1.000} & \cellcolor[HTML]{B6D5F8}1.164 (4/5) & \cellcolor[HTML]{CCE3FD}1.019 & \textcolor[HTML]{8C8C8C}{1.000} & \cellcolor[HTML]{9DC8F7}1.263 (5/5) & \textcolor[HTML]{8C8C8C}{1.000} & \cellcolor[HTML]{CCE3FD}1.012 & \cellcolor[HTML]{9DC8F7}1.240 (5/5) & \cellcolor[HTML]{CCE3FD}1.031 & \cellcolor[HTML]{CCE3FD}1.017 \\
Qwen3-0.6B & \cellcolor[HTML]{CCE3FD}1.077 (3/5) & \cellcolor[HTML]{CCE3FD}1.011 & \textcolor[HTML]{8C8C8C}{1.000} & \cellcolor[HTML]{9DC8F7}1.216 (5/5) & \cellcolor[HTML]{CCE3FD}1.018 & \textcolor[HTML]{8C8C8C}{1.000} & \cellcolor[HTML]{9DC8F7}1.217 (4/5) & \cellcolor[HTML]{CCE3FD}1.017 & \textcolor[HTML]{8C8C8C}{1.000} & \cellcolor[HTML]{9DC8F7}1.217 (4/5) & \cellcolor[HTML]{CCE3FD}1.023 & \textcolor[HTML]{8C8C8C}{1.000} \\
Gemma-3-1B & \cellcolor[HTML]{CCE3FD}1.033 (3/5) & \textcolor[HTML]{8C8C8C}{1.000} & \textcolor[HTML]{8C8C8C}{1.000} & \cellcolor[HTML]{CCE3FD}1.004 (1/5) & \textcolor[HTML]{8C8C8C}{1.000} & \textcolor[HTML]{8C8C8C}{1.000} & \cellcolor[HTML]{CCE3FD}1.037 (3/5) & \cellcolor[HTML]{CCE3FD}1.015 & \textcolor[HTML]{8C8C8C}{1.000} & \cellcolor[HTML]{CCE3FD}1.023 (3/5) & \cellcolor[HTML]{CCE3FD}1.019 & \textcolor[HTML]{8C8C8C}{1.000} \\
Qwen2.5-1.5B & \cellcolor[HTML]{B6D5F8}1.119 (5/5) & \textcolor[HTML]{8C8C8C}{1.000} & \textcolor[HTML]{8C8C8C}{1.000} & \cellcolor[HTML]{CCE3FD}1.098 (4/5) & \textcolor[HTML]{8C8C8C}{1.000} & \textcolor[HTML]{8C8C8C}{1.000} & \cellcolor[HTML]{B6D5F8}1.144 (5/5) & \textcolor[HTML]{8C8C8C}{1.000} & \textcolor[HTML]{8C8C8C}{1.000} & \cellcolor[HTML]{B6D5F8}1.123 (5/5) & \textcolor[HTML]{8C8C8C}{1.000} & \textcolor[HTML]{8C8C8C}{1.000} \\
SmolLM2-1.7B & \cellcolor[HTML]{B6D5F8}1.151 (4/5) & \textcolor[HTML]{8C8C8C}{1.000} & \textcolor[HTML]{8C8C8C}{1.000} & \cellcolor[HTML]{9DC8F7}1.218 (5/5) & \textcolor[HTML]{8C8C8C}{1.000} & \textcolor[HTML]{8C8C8C}{1.000} & \cellcolor[HTML]{B6D5F8}1.130 (3/5) & \textcolor[HTML]{8C8C8C}{1.000} & \textcolor[HTML]{8C8C8C}{1.000} & \cellcolor[HTML]{9DC8F7}1.211 (4/5) & \textcolor[HTML]{8C8C8C}{1.000} & \textcolor[HTML]{8C8C8C}{1.000} \\
Qwen3-1.7B & \cellcolor[HTML]{CCE3FD}1.082 (4/5) & \textcolor[HTML]{8C8C8C}{1.000} & \textcolor[HTML]{8C8C8C}{1.000} & \cellcolor[HTML]{B6D5F8}1.195 (5/5) & \textcolor[HTML]{8C8C8C}{1.000} & \textcolor[HTML]{8C8C8C}{1.000} & \cellcolor[HTML]{B6D5F8}1.171 (4/5) & \textcolor[HTML]{8C8C8C}{1.000} & \textcolor[HTML]{8C8C8C}{1.000} & \cellcolor[HTML]{B6D5F8}1.172 (4/5) & \textcolor[HTML]{8C8C8C}{1.000} & \textcolor[HTML]{8C8C8C}{1.000} \\
\addlinespace[2pt]
Qwen3-4B & \cellcolor[HTML]{CCE3FD}1.090 (4/5) & \textcolor[HTML]{8C8C8C}{1.000} & \textcolor[HTML]{8C8C8C}{1.000} & \cellcolor[HTML]{B6D5F8}1.139 (5/5) & \textcolor[HTML]{8C8C8C}{1.000} & \textcolor[HTML]{8C8C8C}{1.000} & \cellcolor[HTML]{B6D5F8}1.175 (5/5) & \textcolor[HTML]{8C8C8C}{1.000} & \textcolor[HTML]{8C8C8C}{1.000} & \cellcolor[HTML]{B6D5F8}1.171 (5/5) & \textcolor[HTML]{8C8C8C}{1.000} & \textcolor[HTML]{8C8C8C}{1.000} \\
Gemma-3-4B & \cellcolor[HTML]{CCE3FD}1.049 (3/5) & \textcolor[HTML]{8C8C8C}{1.000} & \textcolor[HTML]{8C8C8C}{1.000} & \cellcolor[HTML]{CCE3FD}1.052 (4/5) & \textcolor[HTML]{8C8C8C}{1.000} & \textcolor[HTML]{8C8C8C}{1.000} & \cellcolor[HTML]{CCE3FD}1.033 (3/5) & \textcolor[HTML]{8C8C8C}{1.000} & \textcolor[HTML]{8C8C8C}{1.000} & \cellcolor[HTML]{CCE3FD}1.033 (4/5) & \textcolor[HTML]{8C8C8C}{1.000} & \textcolor[HTML]{8C8C8C}{1.000} \\
\addlinespace[2pt]
Mistral-7B & \cellcolor[HTML]{CCE3FD}1.061 (5/5) & \textcolor[HTML]{8C8C8C}{1.000} & \textcolor[HTML]{8C8C8C}{1.000} & \cellcolor[HTML]{CCE3FD}1.071 (3/5) & \textcolor[HTML]{8C8C8C}{1.000} & \textcolor[HTML]{8C8C8C}{1.000} & \cellcolor[HTML]{B6D5F8}1.127 (5/5) & \textcolor[HTML]{8C8C8C}{1.000} & \textcolor[HTML]{8C8C8C}{1.000} & \cellcolor[HTML]{B6D5F8}1.131 (5/5) & \textcolor[HTML]{8C8C8C}{1.000} & \textcolor[HTML]{8C8C8C}{1.000} \\
Qwen3-8B & \cellcolor[HTML]{CCE3FD}1.045 (4/5) & \textcolor[HTML]{8C8C8C}{1.000} & \textcolor[HTML]{8C8C8C}{1.000} & \cellcolor[HTML]{CCE3FD}1.080 (4/5) & \textcolor[HTML]{8C8C8C}{1.000} & \textcolor[HTML]{8C8C8C}{1.000} & \cellcolor[HTML]{B6D5F8}1.151 (5/5) & \textcolor[HTML]{8C8C8C}{1.000} & \textcolor[HTML]{8C8C8C}{1.000} & \cellcolor[HTML]{B6D5F8}1.147 (5/5) & \textcolor[HTML]{8C8C8C}{1.000} & \textcolor[HTML]{8C8C8C}{1.000} \\
Llama-3.1-8B & \cellcolor[HTML]{CCE3FD}1.053 (5/5) & \textcolor[HTML]{8C8C8C}{1.000} & \textcolor[HTML]{8C8C8C}{1.000} & \cellcolor[HTML]{CCE3FD}1.072 (3/5) & \textcolor[HTML]{8C8C8C}{1.000} & \textcolor[HTML]{8C8C8C}{1.000} & \cellcolor[HTML]{CCE3FD}1.096 (4/5) & \textcolor[HTML]{8C8C8C}{1.000} & \textcolor[HTML]{8C8C8C}{1.000} & \cellcolor[HTML]{B6D5F8}1.117 (5/5) & \textcolor[HTML]{8C8C8C}{1.000} & \textcolor[HTML]{8C8C8C}{1.000} \\
Qwen3.5-9B & \textcolor[HTML]{8C8C8C}{1.000 (0/5)} & \textcolor[HTML]{8C8C8C}{1.000} & \textcolor[HTML]{8C8C8C}{1.000} & \textcolor[HTML]{8C8C8C}{1.000 (0/5)} & \textcolor[HTML]{8C8C8C}{1.000} & \textcolor[HTML]{8C8C8C}{1.000} & \textcolor[HTML]{8C8C8C}{1.000 (0/5)} & \textcolor[HTML]{8C8C8C}{1.000} & \textcolor[HTML]{8C8C8C}{1.000} & \textcolor[HTML]{8C8C8C}{1.000 (0/5)} & \textcolor[HTML]{8C8C8C}{1.000} & \textcolor[HTML]{8C8C8C}{1.000} \\
Qwen3-14B & \textcolor[HTML]{8C8C8C}{1.000 (0/5)} & \textcolor[HTML]{8C8C8C}{1.000} & \textcolor[HTML]{8C8C8C}{1.000} & \cellcolor[HTML]{CCE3FD}1.096 (5/5) & \textcolor[HTML]{8C8C8C}{1.000} & \textcolor[HTML]{8C8C8C}{1.000} & \cellcolor[HTML]{CCE3FD}1.069 (3/5) & \textcolor[HTML]{8C8C8C}{1.000} & \textcolor[HTML]{8C8C8C}{1.000} & \cellcolor[HTML]{CCE3FD}1.058 (2/5) & \textcolor[HTML]{8C8C8C}{1.000} & \textcolor[HTML]{8C8C8C}{1.000} \\
Qwen3.8-27B & \textcolor[HTML]{8C8C8C}{1.000 (0/5)} & \textcolor[HTML]{8C8C8C}{1.000} & \textcolor[HTML]{8C8C8C}{1.000} & \textcolor[HTML]{8C8C8C}{1.000 (0/5)} & \textcolor[HTML]{8C8C8C}{1.000} & \textcolor[HTML]{8C8C8C}{1.000} & \textcolor[HTML]{8C8C8C}{1.000 (0/5)} & \textcolor[HTML]{8C8C8C}{1.000} & \textcolor[HTML]{8C8C8C}{1.000} & \textcolor[HTML]{8C8C8C}{1.000 (0/5)} & \textcolor[HTML]{8C8C8C}{1.000} & \textcolor[HTML]{8C8C8C}{1.000} \\
Qwen3-30B-A3B & \textcolor[HTML]{8C8C8C}{1.000 (0/5)} & \textcolor[HTML]{8C8C8C}{1.000} & \textcolor[HTML]{8C8C8C}{1.000} & \textcolor[HTML]{8C8C8C}{1.000 (0/5)} & \textcolor[HTML]{8C8C8C}{1.000} & \textcolor[HTML]{8C8C8C}{1.000} & \textcolor[HTML]{8C8C8C}{1.000 (0/5)} & \textcolor[HTML]{8C8C8C}{1.000} & \textcolor[HTML]{8C8C8C}{1.000} & \textcolor[HTML]{8C8C8C}{1.000 (0/5)} & \textcolor[HTML]{8C8C8C}{1.000} & \textcolor[HTML]{8C8C8C}{1.000} \\
Qwen3.5-35B-A3B & \textcolor[HTML]{8C8C8C}{1.000 (0/5)} & \textcolor[HTML]{8C8C8C}{1.000} & \textcolor[HTML]{8C8C8C}{1.000} & \textcolor[HTML]{8C8C8C}{1.000 (0/5)} & \textcolor[HTML]{8C8C8C}{1.000} & \textcolor[HTML]{8C8C8C}{1.000} & \textcolor[HTML]{8C8C8C}{1.000 (0/5)} & \textcolor[HTML]{8C8C8C}{1.000} & \textcolor[HTML]{8C8C8C}{1.000} & \textcolor[HTML]{8C8C8C}{1.000 (0/5)} & \textcolor[HTML]{8C8C8C}{1.000} & \textcolor[HTML]{8C8C8C}{1.000} \\
\midrule
Kept / measured & 52/90 & 3/18 & 0/18 & 57/90 & 2/18 & 0/18 & 59/90 & 2/18 & 1/18 & 61/90 & 4/18 & 1/18 \\
\bottomrule
\end{tabular}
}
\end{table*}

On the open-weight LLMs, we deploy fused kernels in whole decode steps and whole training steps\footnote{The code is available at \url{https://wenbinwang12.github.io/KernelFuser/}.}.
In decode, each step generates one token per sequence, so every GEMM multiplies a weight matrix with only one input row per sequence.
Such a GEMM is bound by reading its weights, and the normalization, activation, and residual kernels then cost as much as the GEMMs.
\sys{} fuses each decoder layer into five kernels.
The first is the Q/K/V projection as one GEMM whose epilogue applies the per-head normalization and RoPE and writes the KV cache.
The second is the attention of the new token over the cache.
The third is the output projection with the residual addition.
The fourth runs the gate and up projections in one loop with the activation product, and the fifth is the down projection with the second residual addition.
The largest plan also folds the two layer normalizations into GEMM prologues.
The back-off drops them, because inside the loop over the input the prologue costs more than the kernel that it removes.

We time one decode step of the whole model with every implementation in a CUDA graph (Table~\ref{tab:openweight}).
The timed step covers the embedding of the new token, all decoder layers, and the LM head that computes the logits of the next token.
Across the four GPUs, the gates keep the fused step in 229 of the 360 measured configurations.
The deployed speedup of a model reaches 1.27$\times$ on A100, 1.40$\times$ on A800, and 1.37$\times$ on H100 and H200.
On A800, 12 of the 90 configurations fail the correctness gate, and 6 of these failures belong to the two MoE models.
The whole-model tolerance allows a relative $\ell_2$ error against the FP32 reference of at most 1.5 times the larger error of eager PyTorch and the compiled model, and never more than 0.05.
At the failing shapes of the MoE models, eager PyTorch and the compiled model themselves lie near this cap.
At $1\times256$ tokens on Qwen3-30B-A3B, for example, the fused step has an error of 0.057, and eager PyTorch and the compiled model have 0.059 and 0.057.
The kept configurations run 1.02--1.45$\times$ faster than the faster of the two compiled models and 1.01--1.22$\times$ faster than the same kernels without fusion.
The gain over the same kernels is the part that fusion contributes.
The rest comes from Triton GEMMs that are faster than cuBLAS at these shapes, and it shrinks as the model widens and its GEMMs take a larger share of the step.
The deployed speedup accordingly falls from 1.20--1.40$\times$ for the two smallest SmolLM2 models to 1.05--1.15$\times$ for the 7B and 8B models, and the gates keep no configuration of Qwen3.5-9B, Qwen3.8-27B, or the two MoE models.

Training steps gain less.
At the LM head of a training step, the memory-bound work is as large as the output of the GEMM.
The loss casts the $M\times V$ logits to FP32, takes their log-softmax and gathers the target entries, and the backward pass computes the gradient and casts it back.
We fuse this chain into one kernel that reads the logits from the vendor GEMM, returns the loss, and writes the gradient with respect to the logits, so the backward pass of the loss launches no kernel.
Liger Kernel provides hand-written kernels of this kind~\cite{hsu2024liger}.
For the heads of 18 models at 1024 and 4096 tokens, the gate keeps the fused kernel in 31 of 36 configurations.
There, the head with its loss and backward pass runs 1.01--1.08$\times$ faster than the compiled head.
In the whole training steps on WikiText-2~\cite{merity2017pointer}, the loss takes a smaller share.
With AdamW, the gates keep the fused loss in 11 of the 72 measured steps at 1.011--1.031$\times$.
All eleven are steps of models with at most 1B parameters.
Our Muon configuration applies Muon to the two-dimensional hidden parameters and AdamW to all other parameters.
With Muon, the gates keep 2 of the 72 measured steps.
Both are steps of Qwen2.5-0.5B, at 1.012$\times$ on H100 and 1.017$\times$ on H200.

\subsection{From Kernels to Whole Steps}
\label{subsec:eval-levels}

\begin{figure*}[t]
\centering
\includegraphics[width=0.85\textwidth]{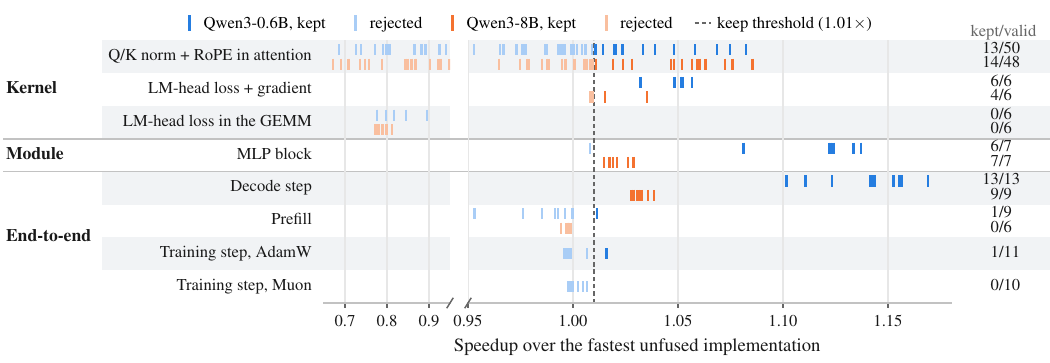}
\caption{The same fusions measured as kernels, in one MLP block, and in whole steps on A800 for Qwen3-0.6B and Qwen3-8B. Each tick is one measured shape at its speedup over the fastest unfused implementation. A dark tick is a shape that the performance gate keeps, and a light tick is a rejected shape. The axis segment left of the break covers $0.65$--$0.95\times$ at one fifth of the scale of the right segment. The numbers on the right give the kept and the valid shapes of each row. Shapes that fail the correctness gate are not drawn. These are one decode shape of Qwen3-0.6B, three decode shapes of Qwen3-8B, two AdamW training shapes, and three Muon training shapes. The training steps are those of Qwen3-0.6B, timed over 30 steps.}
\label{fig:evidence-levels}
\end{figure*}

Decode steps gain in Table~\ref{tab:openweight}, and training steps rarely do.
To find where the gain of a fusion is lost, we measure the same fusions at three levels on A800 (Figure~\ref{fig:evidence-levels}).
A kernel row isolates one operator boundary.
A module row places the fused operators in one MLP block.
An end-to-end row runs the complete decode, prefill, or training step with the shape check enabled.

At the kernel level, the gate keeps the fused attention kernel at 13 of 50 shapes of Qwen3-0.6B and at 14 of 48 shapes of Qwen3-8B.
It keeps the fused loss with its gradient at 10 of 12 shapes, whereas fusing the loss into the LM-head GEMM loses at every shape.
In one MLP block, the gate keeps the fusion at 13 of 14 shapes.
In whole steps, the outcome depends on the kind of step.
The decode step keeps the fusion at all 22 valid shapes, but prefill keeps it at only 1 of 15 shapes and the training step at 1 of 21.

A fusion thus pays in a whole step only when the fused operators take a large share of the step.
In decode they do, because every GEMM is small.
In prefill and training, attention and the loss take a small share, and the gain falls within the noise floor.
On H200, whole prefill steps of four Qwen3 models with the optimized attention kernel also stay within 0.98--1.02$\times$ of the fastest unfused implementation in all 16 configurations.

\subsection{When a Fusion Pays}
\label{subsec:eval-patterns}

\begin{figure*}[t]
\centering
\includegraphics{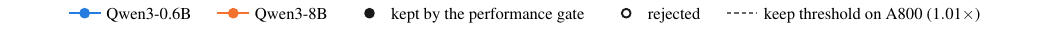}\\[1pt]
\begin{tabular}{@{}c@{\hspace{0.12in}}c@{\hspace{0.12in}}c@{}}
\includegraphics{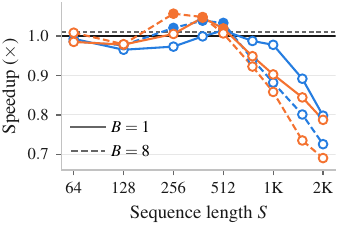} & \includegraphics{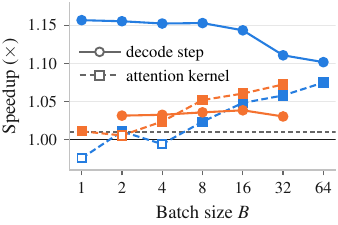} & \includegraphics{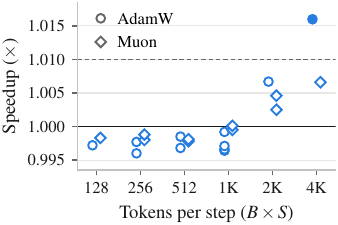} \\
\small (a) Attention kernel & \small (b) Kernel and decode step & \small (c) Training step
\end{tabular}
\caption{Controlled sweeps on A800. (a) The fused attention kernel with Q/K normalization and RoPE over the sequence length $S$ at batch sizes 1 and 8, both with causal masking. (b) The same kernel at $S=256$ and the whole decode step at 256 cached tokens over the batch size $B$. (c) The training step of Qwen3-0.6B with the fused loss over the tokens per step, timed over 30 steps. Every marker is one measured shape at its speedup over the fastest unfused implementation. A filled marker is a shape that the performance gate keeps, and a hollow marker is a rejected shape. Shapes that fail the correctness gate are not drawn.}
\label{fig:sweeps}
\end{figure*}

These measurements show that a step gains only through its kernels.
We therefore examine at the kernel level when a fusion pays and which baseline decides.
The fused attention kernel folds Q/K normalization and RoPE into the prologue of a Triton attention kernel, so each query and key tile is normalized and rotated in registers.
In an attention census, we measure this kernel on nine Qwen3 and Gemma-3 models at batch sizes 1, 8, and 32 and sequence lengths from 128 to 512, with and without causal masking.
On H200, the gate keeps the kernel in 142 of the 216 configurations, where it runs 1.01--1.18$\times$ faster than the fastest unfused implementation.
It keeps 116 of the 144 configurations at batch sizes 8 and 32, but only 26 of the 72 single-sequence configurations.
On A800, the gate keeps 80 of the 216 configurations, and on H100 it keeps 20 of the 24 configurations of Qwen3-8B.

\noindent\textbf{Sequence length and batch size.}
On A800, the fused attention kernel wins only between 256 and 512 tokens and loses at longer sequences, down to 0.69--0.80$\times$ at 2,048 tokens (Figure~\ref{fig:sweeps}a).
The memory traffic of the normalization grows linearly with $S$, while the work of attention grows quadratically.
The saved fraction $f$ therefore shrinks as $S$ grows.
The fusion overhead $c$ does not shrink, because every thread block still normalizes each key tile that it loads (Figure~\ref{fig:prologue}).
Longer sequences thus push the fused kernel below the break-even line.
A census that folds only the normalization into the same Triton attention kernel isolates this effect.
Over 144 configurations per GPU, this kernel beats the same anchor after a separate normalization in 77 configurations on H100 and in 69 on H200, with gains of up to 1.58$\times$ and 1.34$\times$.
Every gain above 1\% holds in a fresh measurement, and a noise floor of 0.01 instead of 0.004 would change four verdicts of this census.

A larger batch helps instead.
At $S=256$, the gain of the attention kernel grows with the batch size up to 1.07$\times$ (Figure~\ref{fig:sweeps}b).
The decode step maintains its gain across batch sizes, at 1.10--1.16$\times$ for Qwen3-0.6B and 1.03--1.04$\times$ for Qwen3-8B.
The training step of Qwen3-0.6B stays within 0.996--1.016$\times$ at every number of tokens, and the gate keeps one shape (Figure~\ref{fig:sweeps}c).

\noindent\textbf{The baseline decides.}
Beating its own anchor is not enough, because the fastest unfused implementation may run a stronger anchor.
Against that implementation, the gate keeps the normalization fusion in 33 configurations on H100 and in 32 on H200, all at sequence lengths up to 256.
At longer sequences, \texttt{torch.compile} calls SDPA, and SDPA is faster than our Triton attention kernel even without the normalization.
The residual epilogue shows the same effect for GEMM.
The fused kernel beats our Triton GEMM with a separate addition in 29 of 32 configurations on H100 and in all 32 on H200.
The gains reach 1.13$\times$ and 1.10$\times$.
cuBLAS adds the residual inside its own GEMM call and stays ahead, so the gate keeps cuBLAS in all configurations on H100 and in 30 of 32 on H200.

\noindent\textbf{Rejected fusions.}
The gate falls back to the unfused path at six further fusion sites.
The sites are normalization in the projection prologue, SwiGLU in the projection epilogue, final normalization in the LM head, the loss in the LM-head epilogue, staged normalization in MoE expert GEMMs, and jagged concatenation with LayerNorm.
Where the anchor is a vendor GEMM, the normalization moves $O(MK)$ bytes against $O(MNK)$ floating-point operations.
Its saved fraction is then small.
cuBLAS keeps the lead even where our fused kernel beats its own Triton anchor.
The SwiGLU epilogue beats its anchor by 1.02--1.06$\times$ and the fused LM-head loss by 1.16--2.20$\times$, and both still lose to cuBLAS.
For the small expert GEMMs in MoE layers, normalization takes a larger share.
Staging it is still slower than the unfused expert path in all 36 configurations on H100 and on H200, because each expert repeats the normalization.
On a public recommendation workload, the fused concatenation and LayerNorm beats \texttt{torch.compile} in all 64 configurations on H100.
It loses to a single PyTorch LayerNorm kernel in 61 of them, because with equal feature lengths the unfused path needs no copy.

\subsection{Cost Model Accuracy}
\label{subsec:eval-agent}


\begin{table}[t]
\centering
\caption{Wrong verdict predictions in the normalization census, out of 144 configurations per GPU. Bold marks the fewest errors in each column.}
\label{tab:planner}
\footnotesize
\setlength{\tabcolsep}{0pt}
\resizebox{1\columnwidth}{!}{%
\begin{tabular*}{\columnwidth}{@{\extracolsep{\fill}}lcccccccc@{}}
\toprule
 & \multicolumn{4}{c}{vs.\ same anchor} & \multicolumn{4}{c}{vs.\ fastest unfused} \\
\cmidrule(lr){2-5}\cmidrule(l){6-9}
Predictor & A100 & A800 & H100 & H200 & A100 & A800 & H100 & H200 \\
\midrule
Cost model & & & & & & & & \\
\quad same GPU & \textbf{10} & \textbf{12} & \textbf{22} & \textbf{16} & \textbf{3} & 10 & \textbf{3} & \textbf{0} \\
\quad other GPU & 29\,/\,24 & 24\,/\,39 & 38 & 34 & 7\,/\,13 & 7\,/\,\textbf{4} & \textbf{3} & 8 \\
Anchor rule & -- & -- & -- & -- & 16 & 22 & \textbf{3} & 12 \\
Length threshold & 19 & 17 & 31 & 19 & 12 & 8 & \textbf{3} & 4 \\
Always fuse & 81 & 99 & 67 & 75 & 114 & 122 & 111 & 112 \\
Never fuse & 63 & 45 & 77 & 69 & 30 & 22 & 33 & 32 \\
\bottomrule
\end{tabular*}
}
\end{table}

The performance gate can judge a fusion only after its kernel is written and timed.
The cost model predicts the verdict before generation from the unfused run and the ledger.
It estimates the fused time as $t_G(1+\hat c)$ from the median fusion overhead $\hat c$ of other model architectures and compares this estimate with the fastest unfused implementation.
We evaluate it on the normalization census.
This census times the anchor with and without the normalization and contains both profitable and unprofitable shapes (Table~\ref{tab:planner}).

Against the fastest unfused implementation, the prediction errors in three configurations on A100, in three on H100, and in none on H200.
The three errors on H100 lie at parity, and the three on A100 are missed fusions that win by 1.08--1.13$\times$.
Most of these verdicts are easy.
In 98 configurations on A100, 108 on H100, and 100 on H200, the headroom is below one, so no fusion overhead can change the answer.
The overhead decides the remaining 46, 36, and 44 configurations.
There the cost model is right in 120 of 126, against 31 errors for an anchor rule that ignores the overhead.
Against the same anchor, the speedups lie closer to one and the verdicts are harder.
There the cost model errors in 10, 22, and 16 configurations, against 19, 31, and 19 for a sequence-length threshold.
Priors from another GPU raise these errors to 29 and 24 on A100 with priors from H100 and H200, and to 38 and 34 on H100 and H200 with priors from each other.
Priors from A800 give 37 errors on A100 although both GPUs share the Ampere architecture, so the fusion overhead transfers across model architectures more reliably than across GPUs.
On A800, the gate keeps the fused kernel in only 22 of 144 configurations.
The cost model errors in 10 configurations with priors from A800, in 7 with priors from H100, and in 4 with priors from H200, against 8 for the length threshold.

\subsection{Kernel Tuning}
\label{subsec:eval-steps}

\begin{table}[t]
\centering
\caption{Speedup of the fused attention kernel over the tuned unfused path after each optimization step. Mean and range give the geometric mean, the minimum and the maximum over 12 configurations per GPU. The last row compares the final with the initial kernel in each configuration.}
\label{tab:opt-steps}
\footnotesize
\resizebox{0.45\textwidth}{!}{
    \begin{tabular}{@{}lrcrc@{}}
\toprule
 & \multicolumn{2}{c}{H100} & \multicolumn{2}{c}{H200} \\
\cmidrule(lr){2-3}\cmidrule(l){4-5}
Step & Mean & Range & Mean & Range \\
\midrule
Initial kernel & 0.35 & 0.22--0.84 & 0.34 & 0.21--0.65 \\
Larger query tiles & 0.70 & 0.47--0.85 & 0.75 & 0.58--0.89 \\
Query-only fusion & 1.00 & 0.87--1.21 & 1.05 & 0.89--1.12 \\
\midrule
Final over initial & 2.86$\times$ & 1.11--4.28$\times$ & 3.13$\times$ & 1.38--5.13$\times$ \\
\bottomrule
\end{tabular}

}
\end{table}

The cost model takes the fusion overhead from past attempts, and the Kernel Synthesizer lowers this overhead once a kernel is correct.
On the fused attention kernel of the two censuses, it kept two optimization steps.
The first uses larger query tiles with BF16 Tensor Core inputs.
The second backs off from the full Q/K fusion to a query-only fusion.
A separate kernel then prepares each key row once instead of once per query tile.
We report both steps on 12 configurations per GPU in Table~\ref{tab:opt-steps}.
The first step speeds up 11 of the 12 configurations on each GPU, and the second speeds up all of them.
Together they make the fused kernel 1.11--4.28$\times$ faster on H100 and 1.38--5.13$\times$ faster on H200.
Against the tuned unfused path, they lift it from 0.22--0.84$\times$ to 0.87--1.21$\times$ on H100 and from 0.21--0.65$\times$ to 0.89--1.12$\times$ on H200.
The final kernel beats the tuned unfused path in 6 of the 12 configurations on H100 and in 11 on H200.

\subsection{Correctness Gate}
\label{subsec:eval-correct}

A faster kernel is useful only if training stays unchanged, and the correctness gate checks this.
To exercise it across model architectures, we replace the SwiGLU activation of 13 checkpoints with a fused forward and backward kernel.
These kernels replace the activation without folding it into an anchor, so the study tests the correctness gate alone.
Three of the checkpoints are MoE models.
All 13 pass BF16 checks at $\mathrm{atol}=\mathrm{rtol}=2\times10^{-2}$ on outputs, logits, and gradients, and the checks cover two routed experts per layer in the MoE models.
At the kernel level these kernels are slower than the PyTorch path, and the performance gate keeps none of them.
In a complete training step of OLMoE-1B-7B~\cite{muennighoff2024olmoe} and Qwen3-30B-A3B on H200, logits and losses are equal to those of the unfused model.
Every parameter update equals the unfused update for OLMoE-1B-7B and agrees within $1.6\times10^{-5}$ for Qwen3-30B-A3B.
Over 60 to 110 optimizer steps on WikiText-2, Qwen3.5-9B and the Qwen3 models with 0.6B, 1.7B, 4B, and 14B parameters reproduce the unfused loss trajectory.
\section{Lessons and Limitations}
\label{sec:lessons}

In this section, we report three lessons from operating \sys{} and then states the limits of our results.

\noindent\textbf{A gate is only as reliable as its reference.}
Evaluating \sys{} taught us this for both gates.
For correctness, an output can be close to an FP32 reference and still disagree with the finite-precision training baseline that users actually run.
Small rounding differences in parameter updates can accumulate over steps.
The correctness gate therefore compares gradients and optimizer updates with those of the unfused model under tolerances fixed in advance.
Comparing whole-model outputs also requires a bound on acceptable drift, because even two correct implementations diverge.
For Qwen3-8B prefill in BF16, the logits of the compiled model and of eager PyTorch differ by 1.4--1.8\% in relative $\ell_2$ norm, and their top-1 tokens differ at up to 3.1\% of the positions.
A model-level tolerance must admit this spread, just as the noise floor of the performance gate admits run-to-run variation.

That noise floor is meaningful only if the timing reference stays fixed.
Across many shapes, TorchDynamo guard failures push the compiled baseline onto a slower fallback path and inflate the speedup of a fusion.
Baselines timed in separate runs drift by up to 24\% on H200.
The timing harness therefore resets TorchDynamo before each configuration and alternates the implementations within one process (Section~\ref{sec:impl}).
Two timings of the same unfused implementation stay within 1\%.

\noindent\textbf{Verdicts belong to shapes.}
With both references fixed, a verdict of the gates becomes a property of the shape, because $f$ and $c$ change with the batch size and the sequence length.
On A800 the fused attention kernel wins only between 256 and 512 tokens (Figure~\ref{fig:sweeps}a).
On H200 the gate keeps it in 116 of 144 batched configurations and in only 26 of 72 configurations of single sequences.
The shape checks of the Kernel Assembler call each fused kernel only at the shapes where it won and keep the unfused path elsewhere.
A fusion is therefore deployable even when it wins at only some shapes.

\noindent\textbf{Verdicts are expensive.}
Each verdict needs a written kernel and timed runs at every target shape.
The largest-first back-off, the cap on synthesis iterations and the roofline target for tuning bound the compute of each plan, and the cost model spends this compute on the plans most likely to pass.
The same budget decides what the Kernel Repository keeps.
It persists only the kernels and patterns of the models in service, because a kernel for every plan, shape and GPU would grow without bound.
A new architecture thus starts without reusable kernels, but the ledger already holds fusion overheads that transfer across architectures.
Against the same anchor, priors from another GPU give more errors than priors from the same GPU on all three GPUs (Table~\ref{tab:planner}), so a new GPU starts colder.

\noindent\textbf{Limitations.}
First, a fusion can gain at most the headroom of its anchor.
Our Triton attention and GEMM anchors trail SDPA and cuBLAS at larger shapes.
On the open-weight models the gate therefore rejects fused attention at long sequences, and the whole-model gains come from decode steps with their small anchors and from the training loss of small models.
Second, the end-to-end training gain is measured on one proprietary model, and we cannot disclose its shapes, absolute timings or further details of the deployment.
The decode gains come from four GPUs of one vendor.
Third, the cost model is evaluated on one fusion type on three GPUs.
On A800, priors from the same GPU make its verdicts against the fastest unfused implementation less accurate than a sequence-length threshold.
Fourth, the correctness gate tests single training steps, and our longest multi-step check covers 110 optimizer steps.
Finally, synthesis is not deterministic, and its variation across repeated runs of the agents remains to be measured.

\section{Related Work}
\label{sec:related}


\noindent\textbf{Compilers and fusion.}
Deep learning compilers lower model graphs to kernels, fusing memory-bound chains with fixed heuristics while offloading matrix multiplications to vendor libraries~\cite{chen2018tvm,openxla2017,lattner2021mlir,ansel2024pytorch2}.
DNNFusion~\cite{niu2021dnnfusion} classifies operators by mapping type to decide which to fuse, AStitch~\cite{zheng2022astitch} stitches memory-intensive operators with hierarchical data reuse, Welder~\cite{shi2023welder} schedules memory accesses across a tile graph, and Chimera~\cite{zheng2023chimera} fuses compute-intensive chains analytically.
FlashFuser~\cite{huang2026flashfuser} expands fusion scope via inter-core connections, while Mirage~\cite{wu2025mirage} searches multi-level tensor programs for equivalent fused forms.
Like \sys{}, Hidet~\cite{ding2023hidet} attaches operators to an anchor as prologues and epilogues, Bolt~\cite{xing2022bolt} fuses epilogues and GEMM/convolution chains into persistent kernels via CUTLASS templates, Korch~\cite{hu2024korch} uses linear programming over decomposed primitives, and the concurrent ComFuse~\cite{mu2026comfuse} compiles memory-intensive subgraphs into compute-intensive kernels.
\sys{} extends this line by having agents write forward and backward kernels in general-purpose languages outside fixed compiler spaces, retaining a fusion only when it beats the fastest unfused implementation on the GPU--vendor libraries included.

\noindent\textbf{Graph substitution and hand-written kernels.}
Graph-rewrite systems—including TASO~\cite{jia2019taso}, sampling-based substitution~\cite{fang2020optimizing}, TENSAT~\cite{yang2021equality}, Rammer~\cite{ma2020rammer}, and Optimus~\cite{yu2026optimus}—apply equivalent rewrites or holistic scheduling while keeping underlying GEMM and attention kernels fixed.
Conversely, hand-written kernels and kernel libraries such as FlashAttention~\cite{flashattention,flashattention2,shah2024flashattention3}, CUTLASS~\cite{cutlass2023}, FlashInfer~\cite{ye2024flashinfer}, GDPA~\cite{xu2026gdpa}, fused GEMM-normalization~\cite{zhou2026norm,graef2024flashnorm}, and Liger Kernel~\cite{hsu2024liger} achieve strong speedups for the specific shapes they target.
\sys{} bridges both: it decomposes optimization into local transformations, uses hand-written kernels as templates and baselines, and synthesizes shape-specific fused variants for new models and GPUs.

\noindent\textbf{Search and LLM-written kernels.}
AutoTVM~\cite{chen2018learning}, Ansor~\cite{zheng2020ansor}, and learned TPU cost models~\cite{kaufman2021learned} predict the run time of compiler-generated schedules; \sys{} instead predicts fusion verdicts before synthesis from unfused profiles and cross-architecture fusion overheads.
For LLM-written kernels, KernelBench~\cite{ouyang2025kernelbench} and TritonBench~\cite{li2025tritonbench} benchmark generation, while RL methods (Kevin~\cite{baronio2025kevin}, CUDA-L1~\cite{li2025cudal1}, AutoTriton~\cite{li2025autotriton}), feedback agents (GEAK~\cite{wang2025geak}, Astra~\cite{wei2025astra}, verification-guided agents~\cite{lange2025robust}, StitchCUDA~\cite{li2026stitchcuda}), and evolutionary agents (AlphaEvolve~\cite{novikov2025alphaevolve}) refine individual kernels.
Closest to \sys{}, KernelFalcon~\cite{pytorch2025kernelfalcon} splits PyTorch models into subgraphs for parallel Triton generation (deferring performance), while concurrent CAKE~\cite{ye2026cake} generates typed, hardware-explicit schedules dispatched by shape.
Unlike these approaches, \sys{} adaptively forms anchor groups and admits only kernels outperforming SOTA.
\section{Conclusion}
\label{sec:conclusion}

In this paper, we presented \sys{}, a system in which LLM agents carry kernel fusion from the choice of operators to deployment.
The agents generate fused forward and backward kernels, and two fixed gates admit a kernel at a given shape only when the model reproduces its parameter updates and the kernel outpaces the fastest unfused implementation.
Without generating a kernel, the cost model forecasts how the performance gate will decide, and the forecast errs in 16 of the 576 census configurations on four GPUs.
With these kernels, the production training of an industrial ranking model runs more than 10\% faster on B200 GPUs.
For 18 open-weight LLMs, the gates keep the fused decode step in 229 of 360 configurations on four GPUs.
Fusing into vendor-grade anchors such as CUTLASS kernels is our next step.

{\footnotesize \bibliographystyle{acm}
\bibliography{sample}}


\end{document}